\documentclass[runningheads]{llncs}
\usepackage[T1]{fontenc}
\usepackage{newtxtext}       %
\usepackage[varvw]{newtxmath}       

\usepackage{booktabs}

\usepackage[T1]{fontenc}
\DeclareUnicodeCharacter{0126}{\Hwithstroke}
\DeclareUnicodeCharacter{0127}{\hwithstroke}

\usepackage{graphicx}
\graphicspath{{figures/}}
\begin{document}
\title{Towards End-to-End Aerial Robotic Litter Collection}
%
%
\author{Dylan Seychell\inst{1}\and
Stefania Livori\inst{1} \and
Luca Abela\inst{2}\and
Michael Saliba\inst{2}\and
Carl J. Debono \inst{3} \and
Gabriel Hili \inst{1}\and
Saviour Formosa\inst{4}\and
Matthew Montebello\inst{1} \and
Konstantinos Makantasis\inst{1} \and
Matthias Bartolo\inst{1}}
\authorrunning{D. Seychell et al.}
%
\institute{Department of Artificial Intelligence, University of Malta \and
Department of Mechanical Engineering, University of Malta \and
Department of Communications and Computer Engineering, University of Malta
\and
Department of Criminology, University of Malta
}
\maketitle              
\begin{abstract}
Unmanned aerial vehicles (UAVs) and AI now support automated litter detection, yet detection alone does not establish whether litter can be physically collected. This is a problem we term the detection-to-collection gap. This paper proposes a two-stream architecture that links aerial sensing, AI-based detection and geolocation, resource-aware planning, and robotic retrieval, using the IEEE Spatial Web as a shared representation between agents. The architecture is grounded in a pilot study of 2,579 UAV records across 11 localities in Malta and Gozo, a simulated collection scenario in NVIDIA Isaac Lab, and rotor downwash measurements showing that a Matrice-class aircraft displaces lightweight litter from 5 to 6m. We formulate retrieval as an energy-constrained GO/NO-GO decision under human oversight and identify the open problems that will shape the next phase of development.

\keywords{Aerial Robotics \and Litter Collection \and
Multi-Agent Coordination \and Resource-Aware Planning \and
Spatial Web}
\end{abstract}



\section{Introduction}
\label{sec:introduction}

%
%
%
%
%
%
%

Litter affects ecosystems, public spaces, and the communities that rely on them. Removing it becomes harder in remote or hard-to-access areas, where conventional methods require time, resources, and human effort. Research into UAV-based monitoring and litter detection has progressed, from early small-object detection studies to the creation of dedicated aerial datasets and AI-based approaches 
\cite{small_litter_detection,detect_litter,soda_dataset,Euvip_Paper,awigs}. However, detecting litter does not establish that it can be collected. We refer to this as the detection-to-collection gap. Moving from aerial perception to physical retrieval introduces challenges involving localisation, accessibility, robotic manipulation, and resource constraints.

\begin{figure}[t]
    \centering
    \includegraphics[width=\textwidth]
        {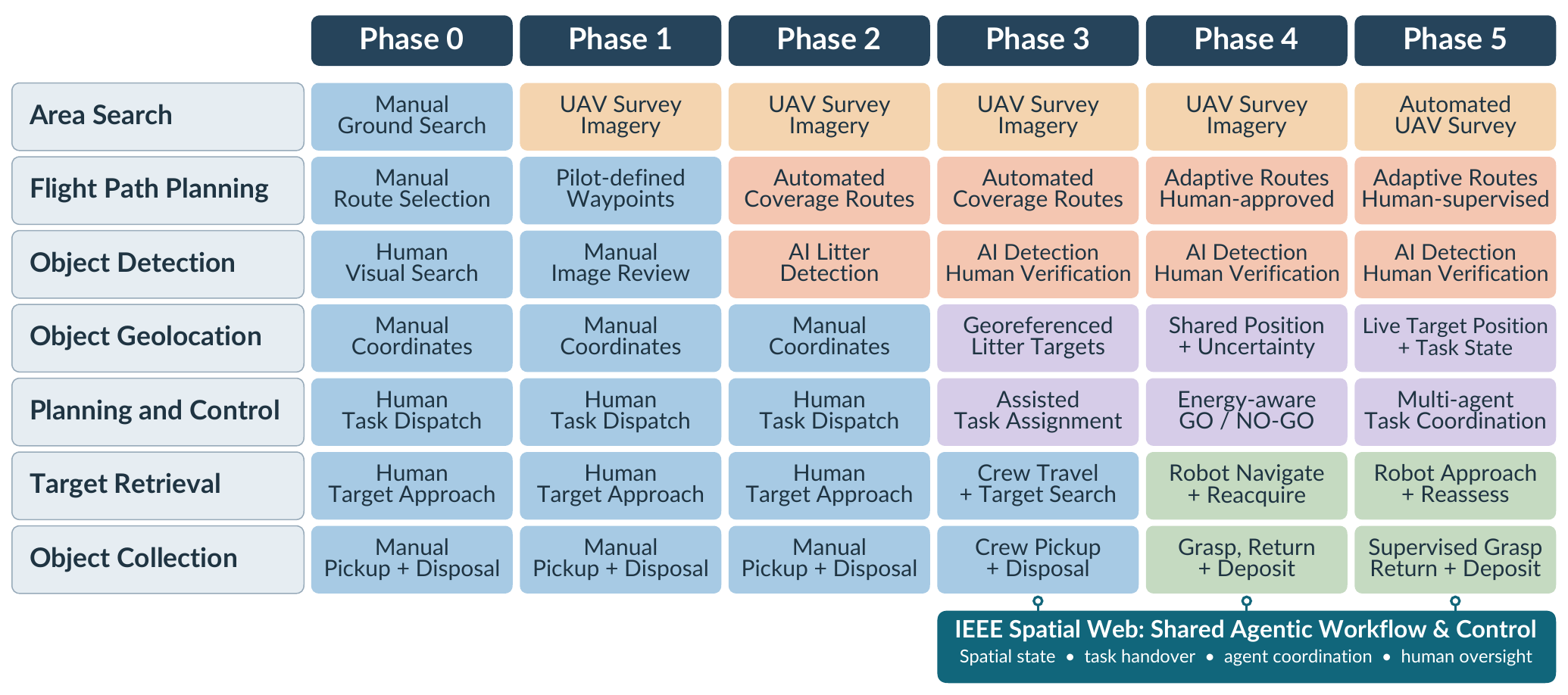}
    \caption{Roadmap for automating litter detection and collection across six phases and seven operational tasks, from manual operations (Phase 0) to coordinated multi-agent retrieval (Phase 5). This paper addresses Phases 3 and 4. Adapted from \cite{soda_dataset}.}
    \label{fig:phase_diagram}
\end{figure}

Fig.~\ref{fig:phase_diagram} illustrates the progression from manual litter collection towards coordinated robotic operations, and we offer it as a reference for positioning work on automated litter management. Our programme began with small-object detection in highly variable backgrounds \cite{small_litter_detection}, formalised aerial litter detection through the SODA dataset \cite{soda_dataset}, and extended it through privileged-information learning \cite{Euvip_Paper} and a review of the field \cite{awigs}. This paper takes stock of that work, focusing on Phases 3 and 4, where spatial observations must become feasible robotic tasks, and identifies where further development is most needed.

This paper proposes a two-stream architecture connecting aerial sensing with robotic collection through the IEEE Spatial Web \cite{IEEE2025IEEE}. The contributions are threefold: (i) an integrated detection-to-collection architecture with a shared representation of litter targets and task state; (ii) field evidence constraining its design, from a pilot survey across Malta and Gozo and downwash measurements on three platforms; and (iii) lessons for the next phase, including an energy-constrained GO/NO-GO formulation for retrieval feasibility under human oversight and the open problems it raises.


\section{Related Work and Research Gaps}
\label{sec:related_work}

%
%
%
%

UAV-based litter monitoring has been widely explored through computer vision and deep learning approaches \cite{bao2018monitoring,fallati2019anthropogenic}. These methods support litter identification from aerial imagery, while dedicated datasets and small-object detection techniques address challenges related to object size, image resolution, and complex backgrounds \cite{soda_dataset,sahi_detection}. Translating image detections into actionable robotic tasks also requires geolocation and an understanding of the surrounding environment \cite{RTK2}.

Aerial manipulation research has examined robotic grasping, payload handling, and physical interaction during flight \cite{khamseh2018aerial}. Recent work has also investigated multi-robot aerial manipulation for floating litter collection \cite{aerial_soft_manipulator_2025}, showing progress toward automated retrieval while highlighting that a single drone's downwash can displace objects before collection. Aerial grippers tend to perform well when they combine lightweight construction with compliant and/or self-centring mechanisms, allowing them to accommodate varied object geometries and tolerate some positioning errors during approach \cite{Lee2024,Appius2022,Ubellacker2024}. However, these studies address detection or grasping in isolation. Few connect field-scale detection to the decision of whether a given target can be safely collected. This paper addresses that detection-to-collection gap.


\section{Proposed End-to-End System Architecture}
\label{sec:architecture}

\subsection{System Overview and Operational Workflow}
\label{subsec:overview}

%
%
%
%

\begin{figure}[ht]
    \centering
    \includegraphics[width=\textwidth]
        {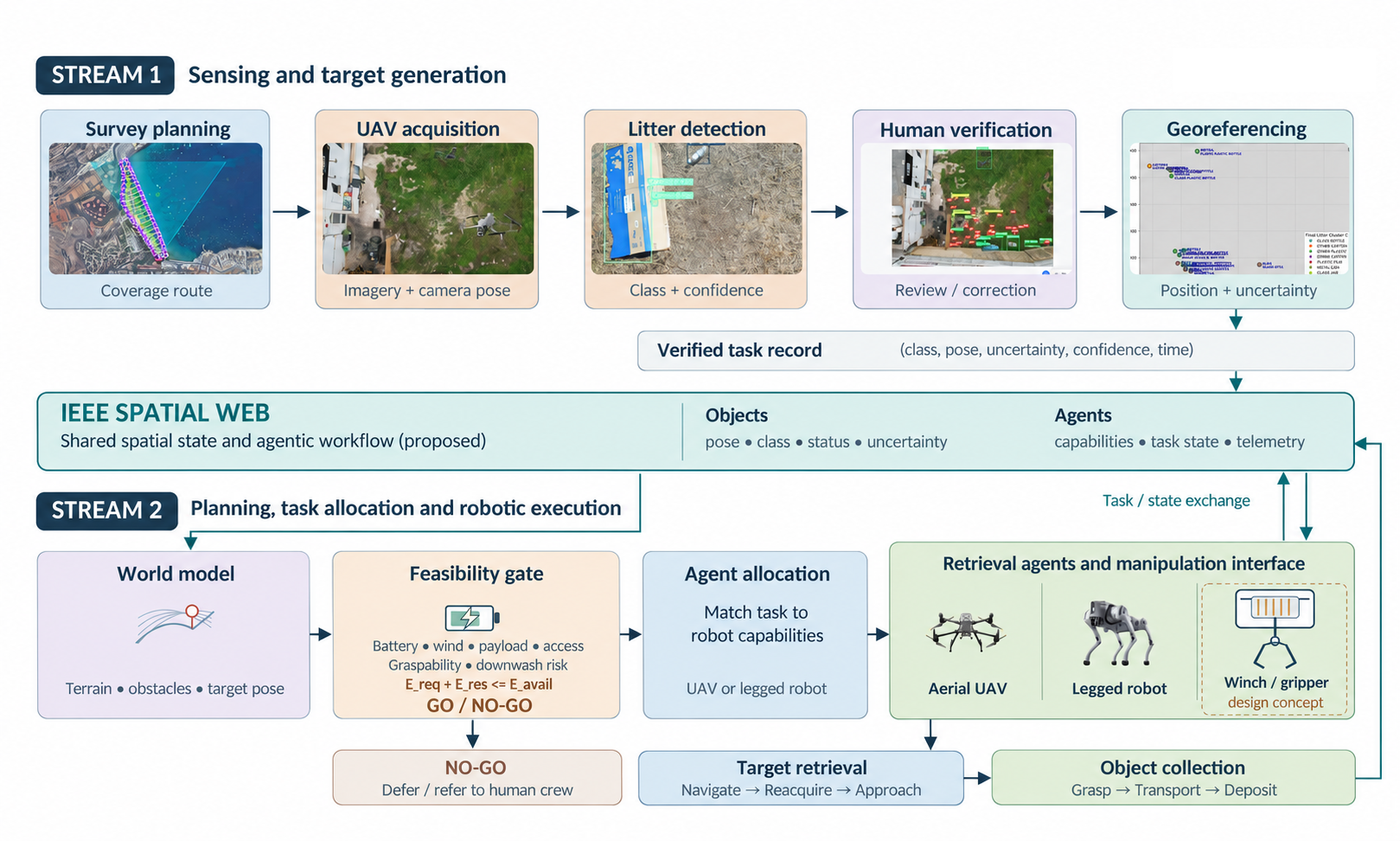}
    \caption{Proposed architecture connecting aerial litter detection with robotic collection. The sensing stream covers UAV survey planning, image acquisition, AI-based detection, human verification and geolocation. The IEEE Spatial Web supports shared spatial information and communication between robotic agents. The collection stream integrates world modelling, resource-aware planning and retrieval feasibility to assess whether a UAV or legged robot can safely collect a target.}
    \label{fig:architecture}
\end{figure}

We model automated litter collection as two interconnected operational streams: \textbf{aerial sensing} and \textbf{robotic collection} as shown in Fig.~\ref{fig:architecture}. This separation reflects the different requirements of identifying litter and physically retrieving it. While sensing prioritises coverage and detection, collection depends on object accessibility, robotic capabilities, and available resources. The streams are connected through a shared spatial representation. This design also allows sensing and retrieval to operate on separate UAVs or across different robotic platforms, without requiring a single vehicle to perform every operation.

\subsection{Aerial Sensing, Perception and Geolocation}
\label{subsec:sensing}

%
%

The sensing stream converts aerial observations into geolocated litter targets. UAV surveys provide imagery for AI-based detection, followed by human verification to reduce false detections and unnecessary robotic deployment. Geolocation algorithms \cite{beach_litter} combine detected object positions in aerial imagery with UAV positioning data to estimate their geographic coordinates. These estimates provide a starting point for robotic retrieval, where localisation uncertainty must also be considered.

A pilot study across Malta and Gozo comprised 18 locality-date visits across 11 localities, producing 2,579 UAV records. Table~\ref{tab:pilot_litter_domains} summarises the detected categories, illustrating the diversity of objects and environments relevant to robotic collection planning.

\begin{table}[ht]
\centering
\caption{Pilot-study UAV records and detected category presence
across Malta and Gozo.}
\label{tab:pilot_litter_domains}
\scriptsize
\setlength{\tabcolsep}{2pt}
\renewcommand{\arraystretch}{1.0}
\begin{tabular*}{\columnwidth}{@{\extracolsep{\fill}}lrrrrrrr@{}}
\toprule
\textbf{Locality} & \textbf{V} & \textbf{N} &
\textbf{L} & \textbf{C} & \textbf{B} &
\textbf{A} & \textbf{P} \\
\midrule
\textbf{Iż-Żebbuġ (Għawdex)} & 3 & 715 & 706 & 234 & 49 & 29 & 136 \\
\textbf{Xagħra} & 2 & 647 & 638 & 279 & 43 & 90 & 204 \\
\textbf{Għasri} & 1 & 71 & 69 & 20 & 1 & 4 & 9 \\
\textbf{Għarb} & 1 & 21 & 21 & 10 & 5 & 0 & 3 \\
\textbf{Nadur} & 1 & 3 & 3 & 0 & 0 & 1 & 0 \\
\midrule
\textbf{Mellieħa} & 4 & 598 & 560 & 252 & 24 & 1 & 100 \\
\textbf{Ħad-Dingli} & 1 & 183 & 182 & 17 & 1 & 1 & 13 \\
\textbf{Imġarr} & 1 & 166 & 157 & 39 & 1 & 1 & 18 \\
\textbf{Ir-Rabat} & 1 & 114 & 114 & 41 & 8 & 9 & 43 \\
\textbf{Birżebbuġa} & 1 & 38 & 35 & 13 & 16 & 0 & 10 \\
\textbf{Qrendi} & 2 & 23 & 23 & 0 & 0 & 0 & 2 \\
\midrule
\textbf{Total} & \textbf{18} & \textbf{2,579} &
\textbf{2,508} & \textbf{905} & \textbf{148} &
\textbf{136} & \textbf{538} \\
\bottomrule
\end{tabular*}
\vspace{2pt}
\parbox{\columnwidth}{\raggedright\scriptsize
\textbf{V}: visits; \textbf{N}: Number of UAV records;
\textbf{L}: litter; \textbf{C}: construction waste;
\textbf{B}: bulky waste; \textbf{A}: animal waste;
\textbf{P}: people (not litter).
Category counts represent records containing each class; multiple classes may occur in one record. The first five localities are in Gozo; the remainder are in Malta.}
\end{table}

\subsection{Spatial Representation and Interoperability}
\label{subsec:spatial_web}

Robotic agents need more than a target location. They also need its uncertainty, attributes, surroundings and task status. The Spatial Web architecture in IEEE P2874 \cite{IEEE2025IEEE} provides the Hyperspatial Modelling Language (HSML) to represent spatial entities and the Hyperspatial Transaction Protocol (HSTP) to exchange them, while Open Geospatial Consortium (OGC) GeoPose describes position and orientation \cite{Open2022OGC}. Each verified detection generates a shared task record holding object class, GeoPose, positional uncertainty, detection confidence, timestamp and task state (open, assigned, collected or deferred). Sensing and retrieval agents read and update this record, so platforms can hand over tasks without direct coupling.




\subsection{Resource-Aware Planning and Decision-Making}
\label{subsec:planning}

With litter targets represented as collection tasks, we propose a resource-aware decision process that considers battery capacity, travel distance, environmental conditions, payload limits, and gripper capabilities. A pre-mission GO/NO-GO assessment, followed by reassessment during execution, would support safe deployment.

We began modelling collection scenarios using NVIDIA Isaac Lab \cite{nvidia2025isaaclabgpuacceleratedsimulation} and Isaac Sim \cite{nvidia_isaacsim}. Building on our earlier UAV surveys, we used captured imagery to reconstruct a rural environment. We adapted the Isaac Lab quadcopter demonstration using a UAV model, adding a bottle target, gripper, collection mission sequence, and battery-aware decision logic.

\begin{figure}[htbp]
    \centering
    \includegraphics[width=\textwidth]{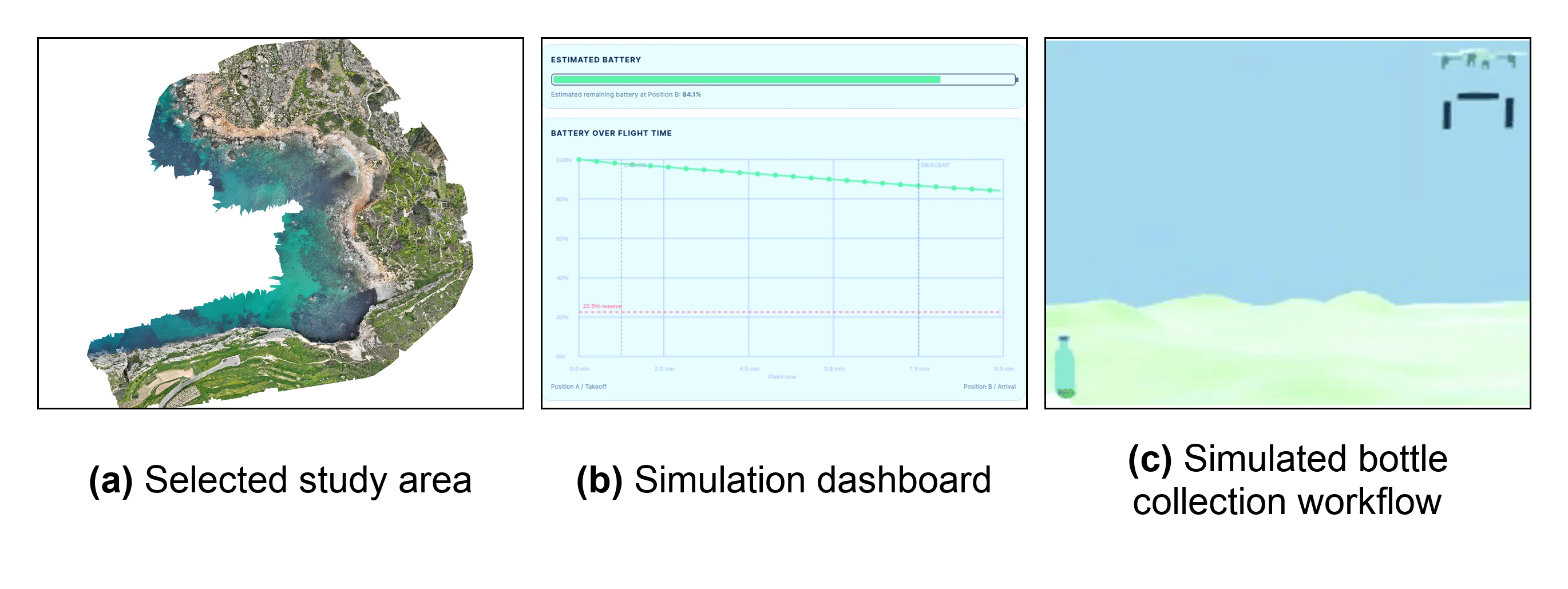}
    \caption{From field observations to simulated robotic litter collection.
        \textbf{(a)} UAV-derived orthophoto from one of the 18 pilot-study visits.
        \textbf{(b)} Interactive simulation prototype for estimating battery consumption under varying operating conditions.
        \textbf{(c)} Simulated UAV and bottle collection scenario
        developed to investigate robotic retrieval.}
        \label{fig:study_area_simulation}
\end{figure}

Fig.~\ref{fig:study_area_simulation} shows the progression from surveyed terrain to the simulated collection scene, which provides a testbed for retrieval decisions before field deployment. We are also exploring world models as a way of predicting retrieval outcomes in this setting.



%
%


\section{Technical Challenges and Field Evidence}
\label{sec:challenges}

%
%

The challenges below are coupled, so a constraint at one stage propagates to the next.

\begin{figure}[t]
  \centering
  \includegraphics[width=0.9\textwidth]{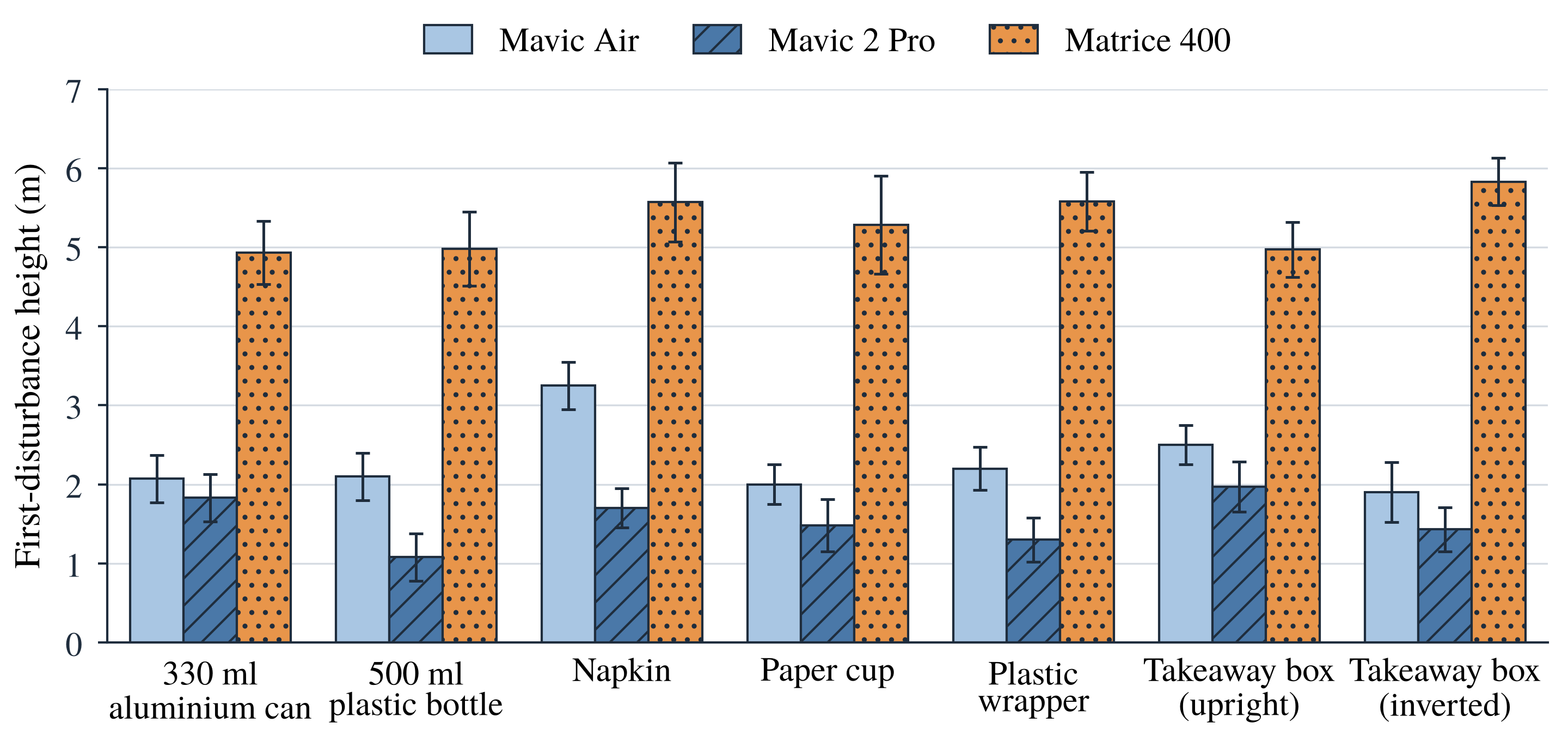}
  \caption{Height at which rotor downwash first displaced each litter item, for three DJI platforms.}
  \label{fig:downwash}
\end{figure}

\begin{description}
    \item[Perception and localisation:] Small litter objects remain difficult to detect due to limited resolution, complex backgrounds, shadows and occlusion \cite{small_litter_detection,sahi_detection,soda_dataset}. The pilot localities (Table~\ref{tab:pilot_litter_domains}) also present varying terrain and vegetation, introducing potential domain shifts \cite{detect_litter}. False detections waste retrieval missions, while geolocation uncertainty from Real-Time Kinematic (RTK) positioning and image-based estimation \cite{beach_litter} determines the gripper's required positional tolerance.

    \item[Downwash and approach geometry:] Existing aerial grasping approaches often assume stationary targets \cite{Appius2022,Ubellacker2024,Kremer2024,Fishman2021}, unlike loose litter affected by rotor downwash. We tested three DJI quadcopters, recording the height at which litter displacement began (Fig.~\ref{fig:downwash}). The Matrice 400 disturbed all items at 5--6\,m, compared with 1--3.5\,m for smaller platforms. The lighter Mavic Air displaced objects from greater heights than the Mavic 2 Pro, suggesting that rotor geometry matters beyond aircraft mass \cite{Bauersfeld2024}. These findings motivate a lightweight, compliant, suspended gripper with sufficient reach and grasping tolerance, allowing retrieval above the displacement threshold while maintaining clearance from people, fauna and flora.

    \item[Energy and feasibility:] A suspended gripper adds mass, hover time and pendulum dynamics, increasing retrieval energy demands \cite{khamseh2018aerial}. Battery state, payload, distance and wind therefore require assessment before and during collection. Since Isaac Lab does not model downwash in the current setup, field measurements provide an additional constraint for retrieval planning.
\end{description}

\section{System Feasibility and Evaluation Framework}
\label{sec:feasibility}

%
%
%
%
%
%
%
%

 We model retrieval as a constrained GO/NO-GO decision, requiring sufficient energy to approach, grasp, and transport an object while maintaining a safe return reserve:
\[
E_{\mathrm{approach}} + E_{\mathrm{grasp}} +
E_{\mathrm{return}} + E_{\mathrm{reserve}}
\leq E_{\mathrm{available}}.
\]

This is assessed alongside accessibility, payload and environmental constraints, with human supervision as a further safeguard. We will evaluate feasibility decisions in Isaac Lab across battery states, target distances, payload masses and wind conditions, using simulated outcomes and predefined safety constraints as reference decisions. Metrics include energy prediction error, false GO rate, retrieval success, and safe return rate \cite{saito2015precision}, along with intervention frequency and overrides, to test whether supervision improves safety without undue operational burden.



\section{Safety, Human Oversight and Regulatory Considerations}
\label{sec:safety}

Retrieval operations maintain visual line of sight, with the remote pilot able to intervene \cite{easa2026ear}. Operations in the EASA Specific category require risk assessment and authorisation under SORA \cite{European2018Specific}, with further requirements in designated U-space airspace \cite{European2021Commission,easa2024uspace}. People appear in 538 pilot records (Table \ref{tab:pilot_litter_domains}), so aerial imagery falls under the GDPR \cite{gdpr2016}. The use of AI in perception and decision-making must be assessed against the EU AI Act according to the system’s intended function \cite{eu2024aiact}. Runtime verification offers a pragmatic route to monitoring safety constraints such as the GO/NO-GO condition during operation \cite{colombo2024runtime}. Ground robots would add risks from navigation and grasping near people.

\section{Conclusion and Future Work}
\label{sec:conclusion}

Detecting litter from the air does not establish whether it can be collected. This paper took stock of work spanning detection, geolocation, simulation and field measurement, and proposed a two-stream architecture to close this detection-to-collection gap, linking aerial sensing to robotic retrieval through a shared Spatial Web representation. Three lessons stand out. Geolocation error, more than detection alone, sets the envelope a gripper must cover. Rotor downwash dominates approach geometry, so a Matrice-class drones must retrieve from above 5 to 6m with a suspended gripper. Simulation does not capture downwash, so field measurement remains essential. Ongoing work explores world models for feasibility prediction, alongside integration of the coordination layer and field validation under human oversight.



\begin{credits}

\subsubsection*{Declaration of Generative AI Use}
Generative AI tools assisted with language refinement and with the visual layout of Figs. 1 and 2. All figure content and data are the authors’ own, and images of previously published techniques are screenshots of the authors’ own work. All research ideas, contributions and conclusions are the authors’ own, and the authors take full responsibility for the manuscript.

\subsubsection*{Funding}
This work was funded by Xjenza Malta through the FUSION R\&I Technology Development Programme Lite, under the projects Aerial Waste Identification and Geolocation System (AWIGS, 2024) and Targeted Aerial Litter Collection (TALC, 2025).



\end{credits}
%
%
%
%

\bibliographystyle{ieeetr} 
\bibliography{references}
\end{document}